\documentclass[conference]{IEEEtran}
\IEEEoverridecommandlockouts

\usepackage{makecell}
\usepackage{cite}
\usepackage{amsmath,amssymb,amsfonts}
\usepackage{subcaption}
\usepackage{microtype}
\usepackage{ragged2e}
\usepackage{enumitem}
\usepackage{balance}
\usepackage{titlesec}

\titlespacing*{\section}{0pt}{6pt}{4pt}
\titlespacing*{\subsection}{0pt}{4pt}{2pt}
\titlespacing*{\subsubsection}{0pt}{3pt}{2pt}
\setlist[itemize]{
leftmargin=*,
itemsep=3pt,
topsep=3pt
}

\usepackage{graphicx}
\usepackage{textcomp}
\usepackage{xcolor}
\usepackage{booktabs}
\usepackage{array}
\usepackage{url}
\usepackage{hyperref}
\usepackage{float}
\usepackage{placeins}
\usepackage{tabularx}
\usepackage{algorithm}
\usepackage{algorithmic}
\usepackage{multirow}
\hypersetup{
colorlinks=true,
linkcolor=blue,
citecolor=blue,
urlcolor=blue
}

\def\BibTeX{{\rm B\kern-.05em{\sc i\kern-.025em b}\kern-.08em
T\kern-.1667em\lower.7ex\hbox{E}\kern-.125emX}}

\begin{document}
\justifying

\title{
\textbf{Calibrated Confidence-Aware Fusion Network (CCAFN) for COVID-19 CT Image Classification}\\[0.3em]

}
\author{
\IEEEauthorblockN{
Tuba Jameel ,
Fatima Asif ,
Ayesha Arshad ,
Zubia Naeem  [GIFT University, Gujranwala]
}

}
\maketitle
\begin{abstract}

The COVID-19 pandemic has created an urgent need for fast and accurate diagnostic systems. While recent advances in deep learning have enabled effective COVID-19 classification from chest CT scans, individual CNNs may lack global contextualization, confidence calibration, and interpretability. This study builds upon the fuzzy rank-based ensemble proposed by Kundu et al., which combines VGG11, WideResNet50-2, and InceptionV3 using a Gompertz-based fusion function. We identify limitations including the use of a fixed empirical Gompertz constant and limited confidence-aware interpretability.We propose the \textbf{Calibrated Confidence-Aware Fusion Network (CCAFN)}, which introduces three main improvements. First, an SE block is integrated into WideResNet50-2 for channel-wise feature recalibration. Second, Temperature Scaling is applied to each backbone to obtain calibrated probability outputs. Third, a Fusion MLP~\cite{kundu2021} learns adaptive weights from the calibrated probabilities and confidence scores of the three backbones. Grad-CAM is additionally applied to each backbone, with the resulting heatmaps aggregated to provide an overall visualization of influential lung regions.The proposed approach was evaluated on the Harvard Dataverse CT and SARS-CoV-2 CT Scan datasets. CCAFN achieved an accuracy of \textbf{94.40\%} with an average confidence of 0.9155 on Harvard Dataverse and \textbf{99.19\%} with an average confidence of 0.9700 on the SARS-CoV-2 dataset. The results demonstrate that CCAFN provides adaptive fusion, calibrated confidence, and improved interpretability while maintaining competitive COVID-19 classification performance.
Github: \url{https://github.com/TubaJameel/CCAFN}
\end{abstract}
\section{Introduction}
\subsection{Research Problem Overview}

The pandemic caused the healthcare sector to operate at full capacity; therefore, quick and reliable tests became necessary. Although RT-PCR was used predominantly, its sensitivity was only about 71\%. Besides that, there are several factors that make RT-PCR unsuitable for many countries due to limited access to laboratory facilities, trained personnel, and time constraints.

That’s the time where CT scans came in. These scans can reveal early signs of COVID in the lungs before the virus shows up in the lab. But reading CTs relies on trained radiologists, and during the worst months, there just weren’t enough to go around. This situation drove a surge in AI systems for automatic COVID-19 detection from CT scans.

Older machine learning techniques used SVM or Random Forest used features  and didn’t do all that well. Once CNNs came on the scene, researchers could use raw CT images, improving results. But single CNNs still often focused only on local features and missed the big picture of infection across the lungs. Ensemble learning~\cite{semwal2024}, which combines several models, tried to fix this, but traditional ensembles usually use fixed weights that don’t adjust to how confident the predictions are for each scan.

\subsection{Context of AI in Healthcare}

Artificial Intelligence (AI) has become an important technology in healthcare, particularly in medical image analysis, where it supports the automated interpretation of complex clinical images. During the COVID-19 pandemic, AI-based medical imaging methods were explored for the rapid analysis and classification of large volumes of chest CT scans. 

Among these approaches, Convolutional Neural Networks (CNNs)~\cite{simonyan2015vgg} have been widely used because of their ability to automatically learn spatial and texture features from medical images. However, individual CNN architectures may capture different characteristics of CT images and may produce varying prediction confidence.  
To improve the reliability of automated medical image classification, ensemble learning ~\cite{semwal2024} can combine predictions from multiple CNN architectures.


\section{Proposed Methodology}
\label{sec:methodology}

The proposed architecture, known as the \textbf{Calibrated Confidence-Aware Fusion Network (CCAFN)}, is for the accurate and robust classification of COVID-19 from chest CT images. The framework retains the three backbones ensemble structure of the baseline ~\cite{kundu2021} architecture while making some improvements on the model in terms of its accuracy and reliability. More precisely, an SE block~\cite{hu2018senet} is added to the WideResNet50-2~\cite{gavas2021deep} backbone network to improve the feature extraction capability of the backbone at the channel level, while a temperature scaling layer~\cite{guo2017calibration} is attached to each backbone to adjust its prediction confidence. Moreover, the Confidence-Aware Fusion MLP learns adaptive fusion coefficients from the calibrated class probabilities and confidence scores of the three backbones. Finally, Grad-CAM~\cite{selvaraju2017} explanations are produced for each backbone and integrated to generate a comprehensive interpretation of the final fused output.

\begin{figure*}[t]
    \centering
    \includegraphics[width=0.95\textwidth]{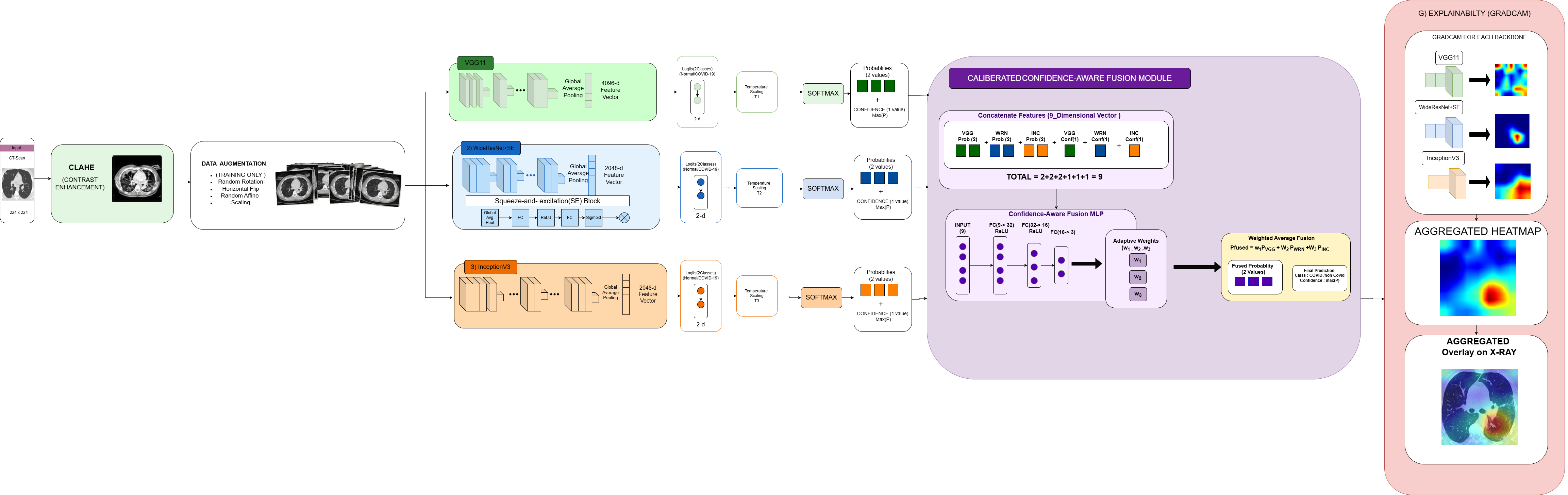}
    \caption{Proposed CCAFN architecture. CT scan $\rightarrow$ CLAHE + augmentation $\rightarrow$ three parallel backbones (VGG11, WideResNet50-2+SE, InceptionV3)  $\rightarrow$ per-model temperature scaling $\rightarrow$ Calibrated Confidence-Aware Fusion Module $\rightarrow$ final classification $\rightarrow$ secondary GradCAM explainability with aggregated heatmap.}
    \label{fig:Architecture}
\end{figure*}
\subsection{Architecture Description}
The designed architecture for the CCAFN model takes an input of a chest CT scan with size $224 \times 224$. To increase the image contrast prior to feature extraction, the method called Contrast Limited Adaptive Histogram Equalization (CLAHE) ~\cite{tjoa2022}~\cite{baihaqi2024} is used. In addition, during training, data augmentation ~\cite{shorten2019} methods such as random rotation, flipping, affine transformation, and scaling are used.

The preprocessed image input is then fed simultaneously into three backbones namely, VGG11, WideResNet50-2 with SE block, and InceptionV3 ~\cite{gavas2021deep}. In VGG11, the 4096-dimensional feature representation is extracted using the built-in classifier layer of the architecture. It provides the two-class logits for COVID-19 and Normal classes. In WideResNet50-2 backbone, an SE block~\cite{hu2018senet} is used immediately after the last residual block and before global average pooling. The SE block helps in recalibrating the features through the use of channel-wise feature selection by using global average pooling along with two fully connected layers using ReLU and Sigmoid activation functions. Finally, using global average pooling, the 2048-dimensional feature vector and the corresponding two-class logits are extracted. Similar to WideResNet50-2, InceptionV3 also provides a 2048-dimensional feature vector using global average pooling.

The logits generated from each of the backbone are then fed into separate learnable temperature scaling~\cite{guo2017calibration} modules. For each of the backbone, a scalar temperature ($T_1$, $T_2$, and $T_3$) is used to calibrate the logits before passing them to the Softmax activation to generate calibrated probabilities and confidence scores. Temperature scaling helps to rectify the tendency of overconfidence in deep neural networks without compromising on the accuracy ~\cite{guo2017calibration}.

These calibrated probabilities from the two backbones and confidence scores from the other three backbones (total nine elements) are combined to form a nine-dimensional feature vector. The feature vector is input to the proposed Confidence-Aware Fusion MLP, which has three fully connected layers (32 $\rightarrow$ 16 $\rightarrow$ 3) with ReLU activations. The network generates the adaptive fusion weight for the three backbones and uses a Softmax layer to normalize the weights such that they add up to one.

Finally, the calculated adaptive weights are applied to compute the weighted average of the calibrated probability distributions of the three backbone networks. The fused probability distribution is then used for class prediction and confidence score computation. To facilitate visualization and increase the interpretability of the results, Grad-CAM ~\cite{selvaraju2017} technique is independently performed on each backbone. The resulting heat maps are combined together to get the CCAFN attention map that is overlaid on the input CT scan to emphasize those regions which have contributed to the final fusion prediction.

The calculated calibrated probability distributions and confidence scores are then inputted into the proposed \textbf{Calibrated Confidence-Aware Fusion Module}. The module operates as follows:

\begin{enumerate}

\item \textbf{Calibrated probabilities:} Each backbone network produces calibrated probability distribution after temperature scaling.

\item \textbf{Confidence Estimation:} The confidence score of each backbone is determined as the maximum calibrated class probability.

\item \textbf{Confidence-aware adaptive weight learning:} The calibrated probabilities (six numbers) and confidence levels (three numbers) are concatenated to create a 9-dimensional feature vector. This vector is then used as input for our proposed Confidence-aware Fusion MLP~\cite{kundu2021} that computes the three adaptive fusion weights. These weights are normalized by using a Softmax layer such that the sum of the weights becomes one.

\item \textbf{Weighted probability fusion:} These computed adaptive weights are multiplied with the calibrated probability distributions from the three backbone models to calculate the fused probability distribution. Finally, the final class is predicted based on the maximum fused probability, while the respective probability is treated as the final confidence level.

\end{enumerate}

Together with the calculated class probabilities and corresponding confidence scores by the three backbone networks, a 9-dimensional feature vector (with six probability values and three confidence values) is created. Then, this 9-dimensional feature vector will be used as the input to the proposed \textbf{Confidence-Aware Fusion MLP}. Three adaptive fusion weights associated with the VGG11, WideResNet50+SE, and InceptionV3 ~\cite{gavas2021deep} backbone networks are learned by the proposed Fusion MLP. Compared with the static Gompertz function used in the base paper, our proposed Fusion MLP is able to learn the fusion strategy directly from the training data and adaptively weigh the predictions of backbone networks on the basis of input CT scan.

In order to ensure the sum of fusion weights is equal to one, these learned fusion weights will be normalized by the Softmax function. Next, these adaptive fusion weights will be used by the \textbf{Weighted Average Fusion} block to fuse the probability distributions of three backbone networks to a single fused probability distribution. The class of highest probability value will be chosen as the prediction result (either \textbf{COVID-19} or \textbf{Normal}), while the highest fused probability will serve as the final calibrated confidence score.
For interpretability, the Grad-CAM~\cite{selvaraju2017} approach is used separately on the three different backbones, generating distinct heatmaps that depict which parts of the image are more important for the prediction of each model. The three Grad-CAM heatmaps are combined together to form an \textbf{aggregated Grad-CAM heatmap} which depicts the combination of all the attentions in our CCAFN framework. Lastly, the aggregation heatmap is superimposed on the original CT scan in order for the physician to see the parts of the lung region that were the most contributive to the final ensemble prediction. Apart from providing visual information, the learned fusion weights $(W_1, W_2, W_3)$ from the Fusion MLP~\cite{kundu2021} give us additional quantitave information regarding the importance of each backbone towards the final classification result.

\subsection{Why this architecture?}

The suggested \textbf{Calibrated Confidence-Aware Fusion Network (CCAFN)} has been designed as the improvement of the baseline ensemble architecture, not as its replacement. The goal was to eliminate the shortcomings of the baseline framework while retaining its strong points. The proposed architecture has been chosen due to the following reasons.

\begin{itemize}

\item \textbf{It mitigates the weaknesses revealed by literature review.} Every new element of the proposed approach is included for solving particular shortcomings of the initial architecture. The SE block ~\cite{hu2018senet} is used to perform feature recalibration in the channel direction for WideResNet50-2 backbone, Temperature Scaling ~\cite{guo2017calibration} solves the problem of poor prediction confidences' calibration in the backbone, and the suggested Confidence-Aware Fusion MLP replaces the static Gompertz weighting scheme with the dynamic fusion scheme based on calibrated probabilities and confidences.

\item \textbf{It is computationally efficient and practical.} The suggested model keeps the traditional CNN-based ensemble structure while adding only lightweight elements such as SE block, Temperature Scaling~\cite{guo2017calibration} blocks, and small Fusion MLP. Moreover, this approach does not cause any extra computational burden and can be easily trained using commodity GPU hardware. On the contrary, the models based on transformers usually demand much more extensive datasets and computational resources.

\item \textbf{It enhances the interpretability of the model.} The offered framework is capable of producing both quantitative and visual interpretations of the prediction process. The weights generated by the Confidence-Aware Fusion MLP show the importance of each backbone network for the resulting prediction, whereas Grad-CAM is performed independently for each backbone in order to produce attention maps, which are further combined into one unified Grad-CAM ~\cite{selvaraju2017} heatmap showing the lungs contributing to the final prediction decision.

\end{itemize}

\begin{table}[H]
\caption{Summary of the Main Contributions of CCAFN}
\label{tab:contributions}
\centering
\footnotesize
\setlength{\tabcolsep}{4pt}
\renewcommand{\arraystretch}{1.15}

\begin{tabular}{p{2.0cm} p{2.4cm} p{2.5cm}}
\toprule
\textbf{Contribution} & \textbf{Purpose} & \textbf{Implementation} \\
\midrule

CCAFN & Adaptive ensemble fusion & Combines VGG-11, WideResNet50-2, and InceptionV3 using confidence-aware adaptive weights \\

Temperature Scaling ~\cite{guo2017calibration} & Confidence calibration & Calibrates the probability outputs of each backbone using learnable temperature parameters \\

SE Block ~\cite{hu2018senet} & Channel-wise feature refinement & Enhances WideResNet50-2 through lightweight channel attention before global average pooling \\

Fusion MLP  ~\cite{kundu2021} & Adaptive prediction weighting & Learns backbone weights from calibrated probabilities and confidence scores instead of using a fixed Gompertz function \\

\bottomrule
\end{tabular}
\end{table}

\section{Experimental Setup}

\subsection{Dataset Configuration}
The performance of the designed CCAFN model was carried out using two public datasets containing CT images. For each of these datasets, a stratified split of 70\%-15\%-15\% for train-validation-test datasets was used considering a random seed of 42 to balance the number of images of each class in all datasets.

\begin{itemize}

\item \textbf{Harvard Dataverse Dataset:} The dataset ~\cite{soares2020}  used in this project includes 4,173 CT scans belonging to two classes (COVID-19 and Non-COVID). 70\%-15\%-15\% stratified splitting of the training-validation-test set has been done based on the dataset with respect to the random seed of 42, from which 2,038 training, 421 validation, and 465 test images were created. Data augmentation has only been applied.

\item \textbf{SARS-CoV-2 CT Scan Dataset:} This dataset ~\cite{eduardo2020} of 2,482 CT images in two categories (COVID-19 and Non-COVID). Stratified train-validation-test splitting of 70\%-15\%-15\% was carried out on this dataset by considering the random seed of 42, and 1,737 training, 372 validation, and 373 test images were obtained. Only data augmentation was done for the training dataset, and validation and test images were preprocessed

\end{itemize}
\subsection{Data Pre-processing and Data Augmentation}

The CT images were scaled to a size of $224 \times 224$ pixels to meet the input requirements of the backbone models. Data augmentation ~\cite{shorten2019} was used for the purpose of enhancing the model's ability to generalize and avoid overfitting; it was only used on the training set. Data augmentations ~\cite{shorten2019} consisted of random horizontal flips, random rotations, and other geometric transformations. The validation and test sets were not augmented, but only resized and normalized.

\subsection{Evaluation Metrics}

The proposed CCAFN was compared to the baseline approach using the same evaluation metrics to facilitate a fair comparison.

Accuracy, Precision, Recall (Sensitivity), Specificity, F1-Score, and ROC-AUC were used to measure the performance of the proposed CCAFN.

\subsection{Hyperparameter Configuration}

\begin{table}[H]
\caption{CCAFN Hyperparameter Configuration}
\label{tab:hyperparams}
\centering
\renewcommand{\arraystretch}{1.2}
\begin{tabular}{ll}
\hline
\textbf{Hyperparameter} & \textbf{Value} \\
\hline
Image size & $224 \times 224$ \\
Batch size & 32 \\
Number of epochs & 50 \\
Optimizer & AdamW \\
Learning rate & $1\times10^{-4}$ \\
Weight decay & $1\times10^{-4}$ \\
Learning rate scheduler & Cosine Annealing LR \\
Loss Function (Backbones) & Cross-Entropy Loss \\
Loss Function (CCAFN) & Negative Log-Likelihood (NLL) Loss \\
Train/Validation/Test split & 70\% / 15\% / 15\% \\
Random seed & 42 \\
SE reduction ratio & 16 \\
Temperature scaling & One learnable temperature per backbone \\
Number of classes & 2 \\
Mixed precision training & Automatic Mixed Precision (AMP) \\
Input channels & RGB (after CLAHE preprocessing) \\
\bottomrule
\end{tabular}
\end{table}

\section{Implementation Plan}

\begin{itemize}
\item \textbf{SE Block:} A Squeeze-and-Excitation (SE) block~\cite{hu2018senet} was added to the WideResNet50-2 ~\cite{gavas2021deep} backbone model between the final residual block and the global average pooling layer. The SE block uses channel-wise feature recalibration through the application of global average pooling followed by two fully-connected layers having ReLU and Sigmoid activations.

\item \textbf{Temperature Scaling:} A learnable temperature scaling layer~\cite{guo2017calibration} was appended to each of the backbone models to calibrate their logits prior to fusion. The calibrated logits were then mapped to calibrated class probabilities, from which class confidence scores were derived for each backbone model.

\item \textbf{Confidence-Aware Fusion MLP:} The confidence-aware fusion network takes the concatenated vector of calibrated class probabilities (six elements) and confidence scores (three elements) from the three backbone models, resulting in a 9-dimensional feature vector. The 9-dimensional feature vector is fed to a lightweight Multi-Layer Perceptron (MLP) comprising three fully-connected layers (32 $\rightarrow$ 16 $\rightarrow$ 3) having ReLU activations. The MLP computes adaptive fusion weights~\cite{kundu2021} for the three backbone models. These fusion weights were used to derive a weighted average of calibrated probability distributions, and the final class prediction is derived from the fused probability distribution.

\item \textbf{Grad-CAM Visualization:} Grad-CAM (Gradient-weighted Class Activation Mapping)~\cite{selvaraju2017} was performed separately on the VGG11, WideResNet50-2, and InceptionV3 backbone models to determine the discriminative areas of the input image that help the model make its prediction. The Grad-CAM maps obtained were then integrated into one CCAFN attention map that reflects the contributions of the three backbones collectively. At last, the integrated map is overlaid onto the input image to obtain an explanation of the influence region for the final prediction made by the fusion method.

\end{itemize}
\subsection{Pseudocode}

\begin{algorithm}[H]
\caption{Forward Pass of the Proposed CCAFN}
\label{alg:ccafn}
\begin{algorithmic}[1]

\REQUIRE Input CT image $I$

\STATE Apply preprocessing and augmentation operations to obtain $I'$

\STATE $z_{VGG} \leftarrow f_{VGG}(I')$
\STATE $z_{WRN} \leftarrow f_{WRN}(I')$
\STATE $z_{Inc} \leftarrow f_{Inc}(I')$

\STATE $\tilde{z}_{VGG} \leftarrow z_{VGG}/T_{VGG}$
\STATE $\tilde{z}_{WRN} \leftarrow z_{WRN}/T_{WRN}$
\STATE $\tilde{z}_{Inc} \leftarrow z_{Inc}/T_{Inc}$

\STATE $p_{VGG} \leftarrow softmax(\tilde{z}_{VGG})$
\STATE $p_{WRN} \leftarrow softmax(\tilde{z}_{WRN})$
\STATE $p_{Inc} \leftarrow softmax(\tilde{z}_{Inc})$

\STATE $c_{VGG} \leftarrow \max(p_{VGG})$
\STATE $c_{WRN} \leftarrow \max(p_{WRN})$
\STATE $c_{Inc} \leftarrow \max(p_{Inc})$

\STATE
$x \leftarrow concat(
p_{VGG},
p_{WRN},
p_{Inc},
c_{VGG},
c_{WRN},
c_{Inc}
)$

\STATE $w \leftarrow g_{\phi}(x)$

\STATE
$\hat{p} \leftarrow
w_{VGG}p_{VGG}
+
w_{WRN}p_{WRN}
+
w_{Inc}p_{Inc}$

\STATE $\hat{y} \leftarrow argmax(\hat{p})$

\STATE $conf \leftarrow \max(\hat{p})$

\RETURN Prediction $\hat{y}$ and confidence score $conf$

\end{algorithmic}
\end{algorithm}

\subsection{Training Procedure}

\begin{itemize}

\item \textbf{Stage 1 - Backbone training:} The backbones VGG11, WideResNet50-2 (SE block), and InceptionV3 ~\cite{gavas2021deep} were individually trained for 50 epochs with AdamW optimization, batch size 32, and CrossEntropy loss function.The checkpoint with the highest validation accuracy was selected for further experimentation.

\item \textbf{Stage 2 -- Confidence-aware Fusion Training:} Pre-trained backbones were incorporated into our proposed CCAFN model. Temperature scaling module, which is learnable, was attached to each backbone and optimized along with the Fusion MLP to calibrate the output logits of the fusion MLP. Calibrated class probabilities and confidence scores from all three backbones were concatenated to get 9-dimensional feature vector, which was used as the input of our Confidence-Aware Fusion MLP.

\item \textbf{Stage 3 -- Adaptive weighted fusion:} Fusion MLP~\cite{kundu2021} learned adaptive weights for three backbones. The learned weights were used to calculate the weighted average of the probability distributions, resulting in final class probabilities, prediction and confidence score.

\item \textbf{Stage 4 -- Evaluation:} Our proposed CCAFN model was evaluated on the independent test set using metrics such as Accuracy, Precision, Recall (Sensitivity), Specificity, F1-score, ROC-AUC, Confusion Matrix Analysis, ROC Curves, Precision-Recall curves, and Grad-CAM Visualizations.

\end{itemize}

\section{Evaluation}
\subsection{Quantitative Evaluation}
The CCAFN method was tested with three backbone methods and the Gompertz model in two separate datasets, Harvard Dataverse~\cite{soares2020} and SARS-CoV-2 ~\cite{eduardo2020}. Evaluation was done based on five factors such as accuracy, precision, recall, specificity, and F1 Score. The results of these tests are provided in tables below.

\begin{table}[H]
\centering
\footnotesize
\setlength{\tabcolsep}{3pt}
\renewcommand{\arraystretch}{0.9}
\caption{Performance comparison of backbone models with the proposed CCAFN on Harvard Dataverse}
\label{tab:performance_metrics_Harvard_Dataverse}

\begin{tabular}{lccccc}
\hline
\textbf{Metric} &
\textbf{InceptionV3} &
\textbf{VGG11} &
\textbf{\makecell{WideResNet\\+SE}} &
\textbf{Gompertz} &
\textbf{\makecell{CCAFN\\(Ours)}} \\
\hline
Accuracy & 0.8796 & 0.9011 & 0.9183 & 0.9890 & 0.9440 \\
Precision & 0.9143 & 0.9237 & 0.9350 & 0.9882 & 0.9678 \\
Recall & 0.9249 & 0.9451 & 0.9566 & 0.9881 & 0.9566 \\
Specificity & 0.7479 & 0.7731 & 0.8067 & 0.9880 & 0.9075 \\
F1 Score & 0.9195 & 0.9343 & 0.9457 & 0.9879 & 0.9622 \\
\hline
\end{tabular}
\end{table}

As observed from the Tables~\ref{tab:performance_metrics_Harvard_Dataverse} the performance of the proposed CCAFN was exceptionally good for both of the dataset under consideration.

For the Harvard Dataverse dataset, the CCAFN achieved an accuracy of 94.40\%, precision of 96.78\%, recall of 95.66\%, specificity of 90.75\% and an F1-score of 96.22\%.

It was better than the results obtained by each of the backbone networks like InceptionV3, VGG. While the Gompertz model
achieved slightly better performance for this dataset, the CCAFN approach provides superior interpretability through calibrated predictions and adaptive confidence-aware

\begin{table}[H]
\centering
\footnotesize
\setlength{\tabcolsep}{3pt}
\renewcommand{\arraystretch}{0.9}
\caption{Performance comparison of backbone models with the proposed CCAFN on the SARS-CoV-2 dataset}
\label{tab:backbone_comparison_SARSCoV2}

\begin{tabular}{lccccc}
\hline
\textbf{Metric} &
\textbf{InceptionV3} &
\textbf{VGG11} &
\textbf{\makecell{WideResNet\\+SE}} &
\textbf{Gompertz} &
\textbf{\makecell{CCAFN\\(Ours)}} \\
\hline
Accuracy & 0.9223 & 0.9812 & 0.9920 & 0.9893 & 0.9919 \\
Precision & 0.9649 & 0.9840 & 1.0000 & 0.9893 & 1.0000 \\
Recall & 0.8777 & 0.9787 & 0.9840 & 0.9893 & 0.9840 \\
Specificity & 0.8777 & 0.9787 & 0.9840 & 0.9893 & 0.9999 \\
F1 Score & 0.9192 & 0.9813 & 0.9920 & 0.9893 & 0.9919 \\
\hline
\end{tabular}
\end{table}
Table \ref{tab:backbone_comparison_SARSCoV2} reports that, for the SARS-CoV-2 dataset, the accuracy, precision, recall, specificity, and F1-score of the proposed CCAFN achieve 99.19\%, 100\%, 98.40\%, 99.99\%, and 99.19\%, respectively. From the comparison results, it can be observed that our CCAFN performs comparable to other backbones in terms of accuracy, precision, recall, and F1-score, and achieves slightly better results than other networks on the SARS-CoV-2 dataset. In addition, our method obtains an extremely high sensitivity and specificity, which are 98.40\% and 99.99\%, respectively.

\begin{figure*}[t]
\centering

\begin{subfigure}[t]{0.32\textwidth}
    \centering
    \includegraphics[width=\linewidth]{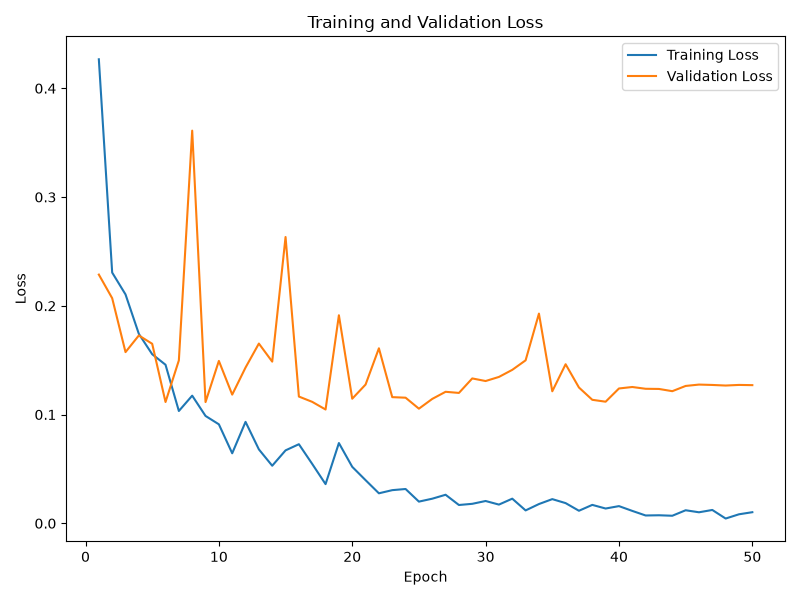}
    \caption{VGG11}
    \label{fig:vgg11_loss_harvard}
\end{subfigure}
\hfill
\begin{subfigure}[t]{0.32\textwidth}
    \centering
    \includegraphics[width=\linewidth]{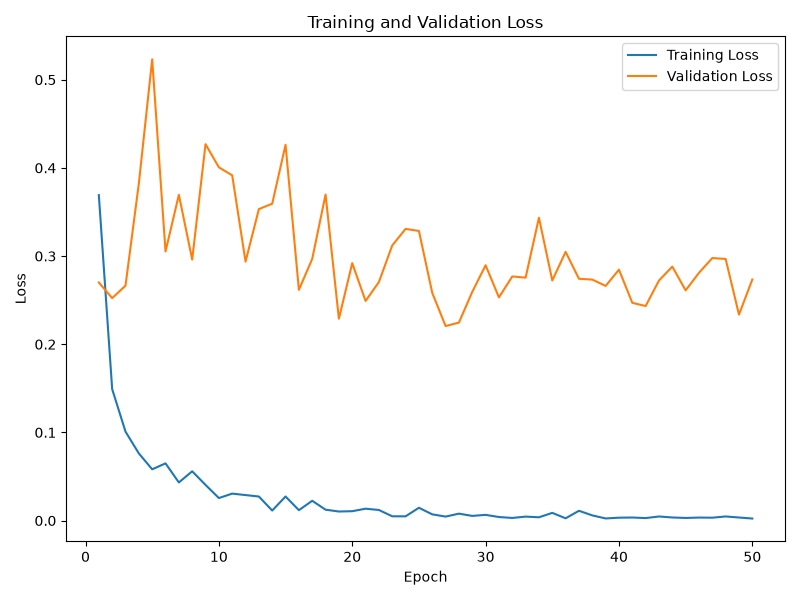}
    \caption{WideResNet50+SE}
    \label{fig:wideresnet_loss_harvard}
\end{subfigure}
\hfill
\begin{subfigure}[t]{0.32\textwidth}
    \centering
    \includegraphics[width=\linewidth]{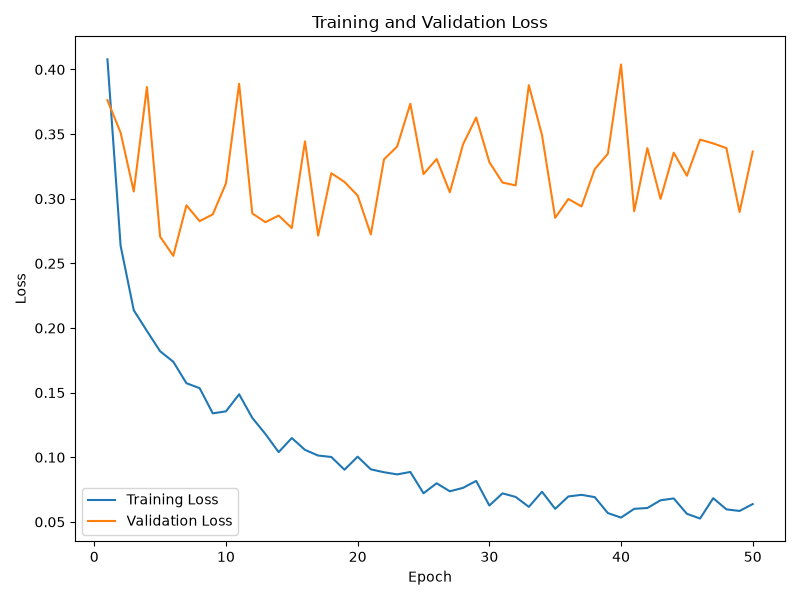}
    \caption{InceptionV3}
    \label{fig:inception_loss_harvard}
\end{subfigure}

\caption{Training loss curves of the three backbone models on the Harvard Dataverse dataset.}
\label{fig:harvard_loss_curves}

\end{figure*}
\begin{figure*}[t]
\centering

\begin{subfigure}[t]{0.32\textwidth}
    \centering
    \includegraphics[width=\linewidth]{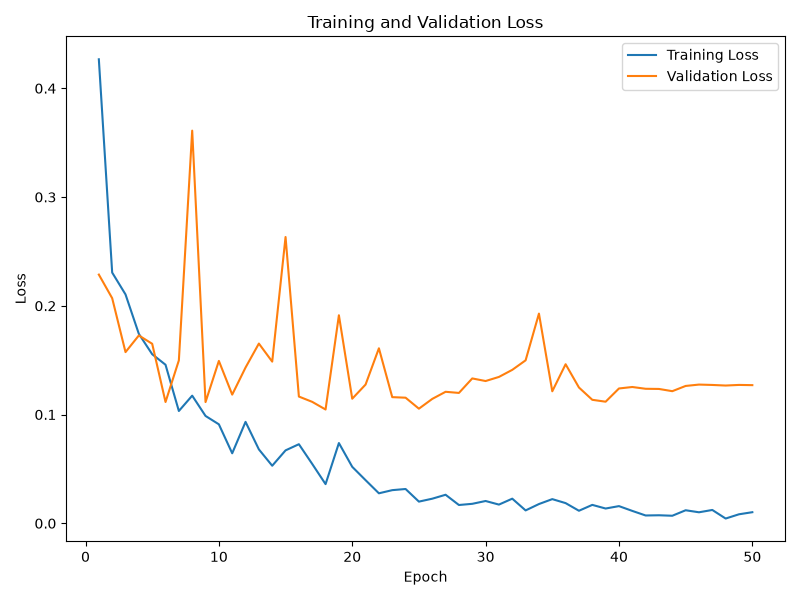}
    \caption{VGG11}
    \label{fig:vgg11_loss_sars}
\end{subfigure}
\hfill
\begin{subfigure}[t]{0.32\textwidth}
    \centering
    \includegraphics[width=\linewidth]{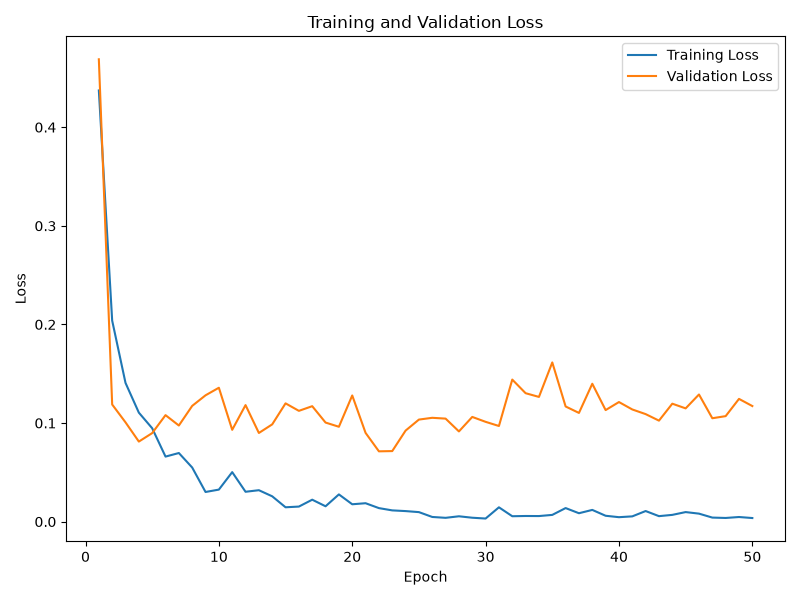}
    \caption{WideResNet50+SE}
    \label{fig:wideresnet_loss_sars}
\end{subfigure}
\hfill
\begin{subfigure}[t]{0.32\textwidth}
    \centering
    \includegraphics[width=\linewidth]{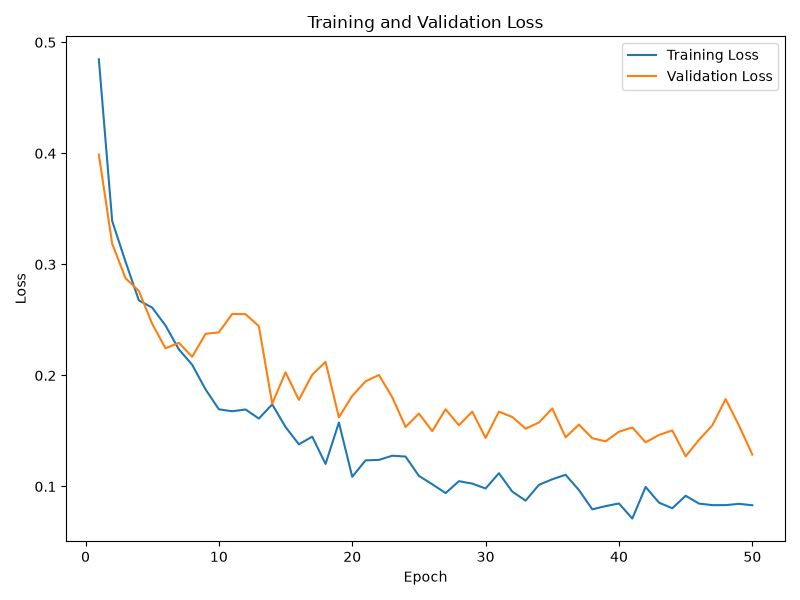}
    \caption{InceptionV3}
    \label{fig:inception_loss_sars}
\end{subfigure}

\caption{Training loss curves of the three backbone models on the SARS-CoV-2 dataset.}
\label{fig:sars_loss_curves}

\end{figure*}

 The perfect value of precision reveals that there are no false positives, whereas the high value of recall confirms the capability of the CCAFN model to accurately classify almost all COVID-19 positive cases.

\begin{table}[H]
\centering
\caption{Class-wise performance comparison of the Gompertz model and the proposed CCAFN.}
\label{tab:ccafn_classwise_comparison}

\resizebox{\columnwidth}{!}{%
\begin{tabular}{llcccc}
\hline
\textbf{Dataset} & \textbf{Model} & \textbf{Class} & \textbf{Precision} & \textbf{Recall} & \textbf{F1-Score} \\
\hline

\multirow{4}{*}{Harvard}
& Gompertz & COVID      & 0.98 & 0.99 & 0.98 \\
& Gompertz & Non-COVID  & 0.98 & 0.99 & 0.98 \\
& CCAFN (Ours) & COVID      & 0.97 & 0.96 & 0.96 \\
& CCAFN (Ours) & Non-COVID  & 0.88 & 0.91 & 0.89 \\
\hline

\multirow{4}{*}{SARS-CoV-2}
& Gompertz & COVID      & 0.99 & 0.99 & 0.98 \\
& Gompertz & Non-COVID  & 0.98 & 0.98 & 0.98 \\
& CCAFN (Ours) & COVID      & 1.00 & 0.98 & 0.99 \\
& CCAFN (Ours) & Non-COVID  & 0.98 & 1.00 & 0.99 \\
\hline

\end{tabular}
}
\end{table}

Table \ref{tab:ccafn_classwise_comparison} illustrates the class-wise comparison between the reference Gompertz model and the proposed CCAFN on the Harvard Dataverse and SARS-CoV-2 datasets through the evaluation of Precision, Recall, and F1-Score for the COVID and Non-COVID classes.

The Gompertz model on the Harvard Dataverse database demonstrates exceptionally accurate and balanced results, as the Precision, Recall, and F1-Score for both classes equal 0.98 to 0.99. The developed CCAFN model achieved Precision, Recall, and F1-Score equal to 0.97, 0.96, and 0.96 for the COVID class and 0.88, 0.91, and 0.89 for the Non-COVID class. Thus, despite the high performance of the Gompertz model in terms of class-wise measures, the proposed CCAFN algorithm was able to identify COVID-19 cases and provide a confidence-aware fusion method.
The current CCAFN model demonstrated its class-wise superiority on the SARS-CoV-2 dataset. For the COVID class, the model achieved Precision, Recall, and F1-Score equal to 1.00, 0.98, and 0.99, respectively. For the Non-COVID class, the algorithm demonstrated excellent results, as it achieved Precision, Recall, and F1-Score equal to 0.98, 1.00, and 0.99. Consequently, it can be concluded that the confidence-aware fusion performed correctly in case of both classes.

Overall comparison of the proposed CCAFN and reference Gompertz models on the Harvard Dataverse and SARS-CoV-2 CT scan datasets. On the Harvard Dataverse dataset, the Gompertz formulation demonstrated better results in terms of accuracy (98.90\%), precision (98.82\%), recall (98.81\%), specificity (98.80\%) and F1-score (98.81\%) compared to the proposed CCAFN with accuracy (93.33\%), precision (94.87\%), recall (96.24\%), specificity (84.87\%), and F1-score (95.55\%).

However, on the SARS-CoV-2 dataset, the proposed CCAFN surpassed the Gompertz formulation in terms of most evaluation criteria. The proposed CCAFN achieved accuracy (99.46\%), precision (100.00\%), recall (98.93\%), and F1-score (99.46\%), while the Gompertz formulation reached accuracy (98.93\%), precision (98.93\%), recall (98.93\%), and F1-score (98.93\%). Thus, these results demonstrate that although the Gompertz formulation is still very effective on the Harvard Dataverse dataset, the proposed confidence-aware fusion approach exhibits higher generalization power on the SARS-CoV-2 dataset and, at the same time, allows for adaptive weight computation and interpretable modeling by means of explicit confidence estimation.

\subsection{Loss Curve Analysis of the Harvard Dataverse Dataset}
The training and validation loss curves of VGG11, WideResNet+SE, and InceptionV3 models are presented in Figure~\ref{fig:vgg11_loss_harvard},~\ref{fig:wideresnet_loss_harvard} and~\ref{fig:inception_loss_harvard} for the Harvard Dataverse dataset. Initially, the loss decreases sharply for both training and validation sets as networks learn how to extract important features from the image. With the continuation of training, the decrease slows down showing the convergence of the network.

As can be seen from the figure, the training and validation loss curves display practically the same trend with a few differences. It means that the learning process of the proposed neural network model is efficient for both the training samples and unseen validation samples without any signs of overfitting.

After finishing the training process, the loss curves stabilize indicating the successful optimization. However, the validation loss curve stays slightly higher compared to the training one; but still, the difference is quite small. It indicates the high generalization ability of the CCAFN on the Harvard Dataverse dataset.
Consequently, the obtained plots of the loss function clearly show that the proposed CCAFN exhibits the stable convergence, optimization and learning ability on the SARS-CoV-2 data set, that matches the best quantitative results obtained from experiments.
\subsection{Loss Curve Analysis of the SARS-CoV-2 Dataset}
Figures~\ref{fig:vgg11_loss_sars},~\ref{fig:wideresnet_loss_sars} and~\ref{fig:inception_loss_sars} present the loss curves of the training and validation sets of the VGG11, WideResNet+SE and InceptionV3 networks respectively for the SARS-CoV-2 set.
During the first epoch the loss of the models rapidly decreases which implies the networks are able to learn the features of CT Scan images well. As the training proceeds further, the loss decrease rate becomes slower, and the curves tend to reach the stable levels.

All the loss curves of the three backbone models demonstrate similar tendencies during the whole training process with insignificant differences between each other. This behavior means that the neural networks effectively learned the discriminative features and generalized them well on the unseen validation samples. While comparing the loss curve analysis of the Harvard Dataverse dataset and SARS-CoV-2 dataset, one can note the faster convergence and lower loss values of SARS-CoV-2 dataset.

The WideResNet+SE network is discovered to be the most stable in terms of convergence compared to other two backbone networks, where both the VGG11 and InceptionV3 backbone networks successfully optimize with very insignificant differences in training and validation loss. The robust features extracted from these backbone networks are then combined by the Confidence-Aware Calibration Fusion Network (CCAFN).

In conclusion, from the plotted loss curves above, it is evident that all the three backbone networks converge very well with stable optimizations on the SARS-CoV-2 dataset. Good feature representations extracted from the backbone networks play an integral part in obtaining better classification results using the proposed CCAFN.

As is evident from the findings of loss curve analysis, it is clear that all three backbone models are capable of converging on the Harvard Dataverse and SARS-CoV-2 datasets. The training and validation losses for both the datasets have been decreasing gradually throughout the training process. But the validation loss and convergence in case of the SARS-CoV-2 dataset is more stable than in case of the Harvard Dataverse dataset; this indicates a more uniform image distribution. All in all, the generated loss curves confirm the reliability of the features that the backbones models produce, which are utilized efficiently by CCAFN for classification purposes.

\begin{figure}[!ht]
    \centering
    \includegraphics[width=0.40\textwidth]{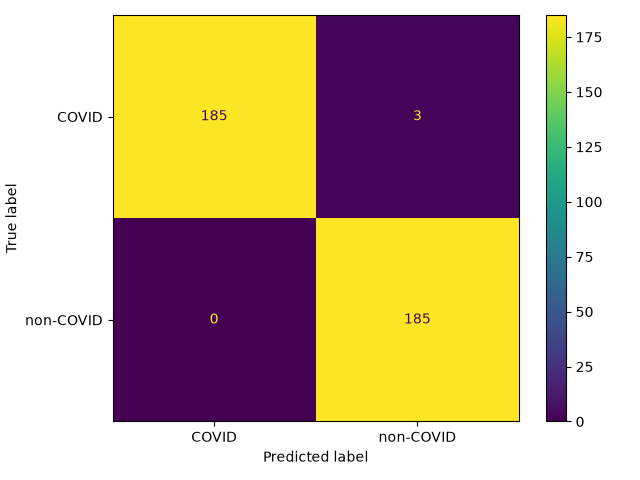}
    \caption{Confusion matrix heatmap of CCAFN on SARS-CoV-2}
    \label{fig:ccafn_cm_sars}
\end{figure}

\begin{figure}[!ht]
    \centering
    \includegraphics[width=0.40\textwidth]{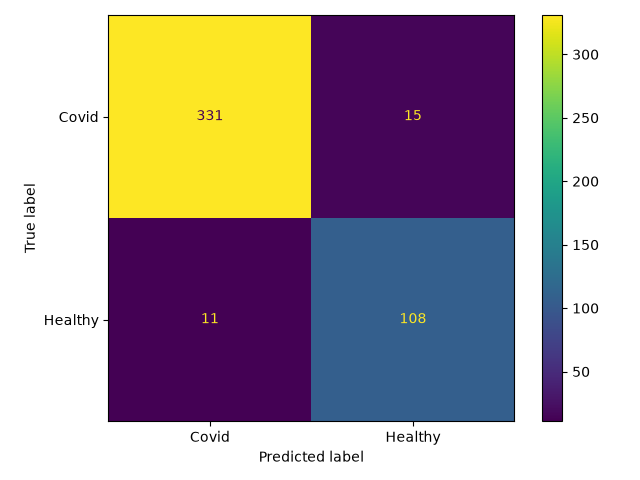}
    \caption{Confusion matrix heatmap of CCAFN on Harvard Dataverse}
    \label{fig:ccafn_cm_harvard}
\end{figure}
The confusion matrices depicted in Fig.~\ref{fig:ccafn_cm_sars} and Fig.~\ref{fig:ccafn_cm_harvard} show the effectiveness of the proposed framework in differentiating between the two categories of samples (COVID-19 and Non-COVID).

In regard to the \textbf{SARS-CoV-2 CT Scan dataset}, the classifier correctly identified 185 of 188 samples from the category of COVID-19 and all 185 samples from the category of Non-COVID. It made just three mistakes, meaning that the samples that belonged to the category of COVID-19 but were classified by the proposed classifier as Non-COVID samples. None of the samples from the category of Non-COVID were misclassified.\

In regard to the \textbf{Harvard Dataverse dataset}, the proposed model correctly identified 331 of 346 samples of the first category and 108 samples of the Healthy category, however, there were 15 misclassification in the first case and 11 in the second one.
In general, most samples lie around the diagonal line in both confusion matrix graphs, implying that there are very few cases of incorrect classifications. The results above clearly show that the proposed adaptive confidence-based fusion method has effectively merged the capabilities of the VGG11, WideResNet50+SE, and InceptionV3 architectures.

\begin{figure}[!ht]
    \centering
    \includegraphics[width=0.40\textwidth]{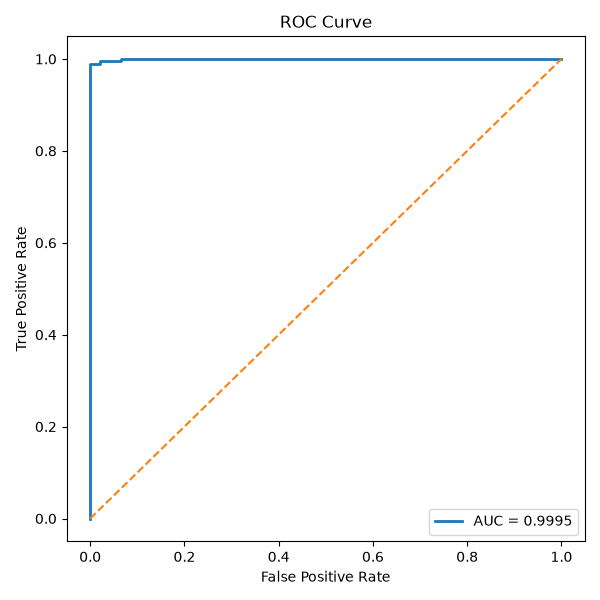}
    \caption{ROC curve of CCAFN on SARS-CoV-2.}
    \label{fig:ccafn_roc_sars}
\end{figure}

The ROC curve of the proposed CCAFN on the SARS-CoV-2 CT Scan data set is presented in Figure~\ref{fig:ccafn_roc_sars}. The curve is positioned almost at the very top left end of the plot, suggesting that the model has a very high true positive rate (TPR) and a very low false positive rate (FPR). The proposed method obtained an AUC of 0.9995, which indicates that it has very good discrimination power for classifying between COVID and Non-COVID CT scans. This very good ROC result is congruent with the high accuracy, precision, recall, specificity, and F1-score obtained by the proposed method on the SARS-CoV-2 data set.
\begin{figure}[!ht]
    \centering
    \includegraphics[width=0.40\textwidth]{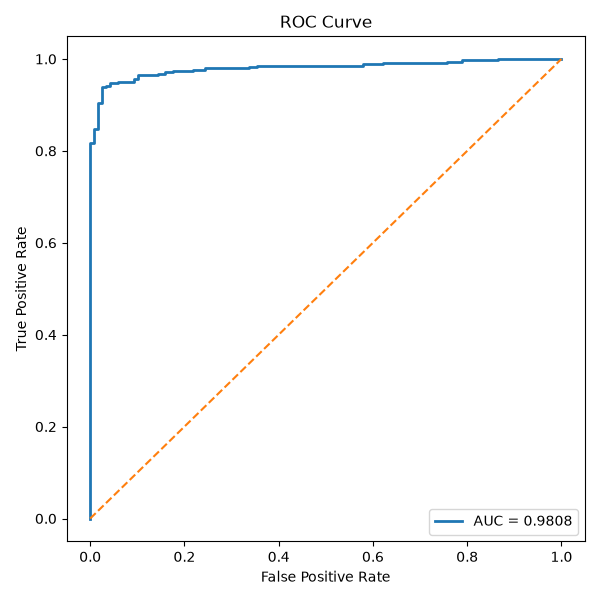}
    \caption{ROC curve of CCAFN on Harvard Dataverse.}
    \label{fig:ccafn_roc_harvard}
\end{figure}

In Figure~\ref{fig:ccafn_roc_harvard}, the ROC curve of the proposed CCAFN algorithm is shown for the Harvard Dataverse dataset. The curve lies close to the top left corner of the plot, suggesting that the classifier possesses a high TPR and a low FPR regardless of varying classification threshold values. An AUC value of 0.9808 is obtained by the model, which shows excellent discriminative power for the classification of the COVID-19 and non-COVID CT images. Comparing with the SARS-CoV-2 dataset, the ROC curve is not so steep at the origin, which means there is a slight increase in the FPR due to greater variation in the Harvard dataset. However, the obtained AUC value shows that the proposed CCAFN performs well for the discrimination in this dataset as well.

For the SARS-CoV-2 CT Scan data set, the AUC value is 0.9995 and therefore there is perfect separation of the classes for this particular data set. On the other hand, the value of the AUC for the Harvard Dataverse data set is 0.9808.

\subsection{Qualitative Evaluation}

\begin{figure}[H]
    \centering
    \includegraphics[width=0.45\textwidth]{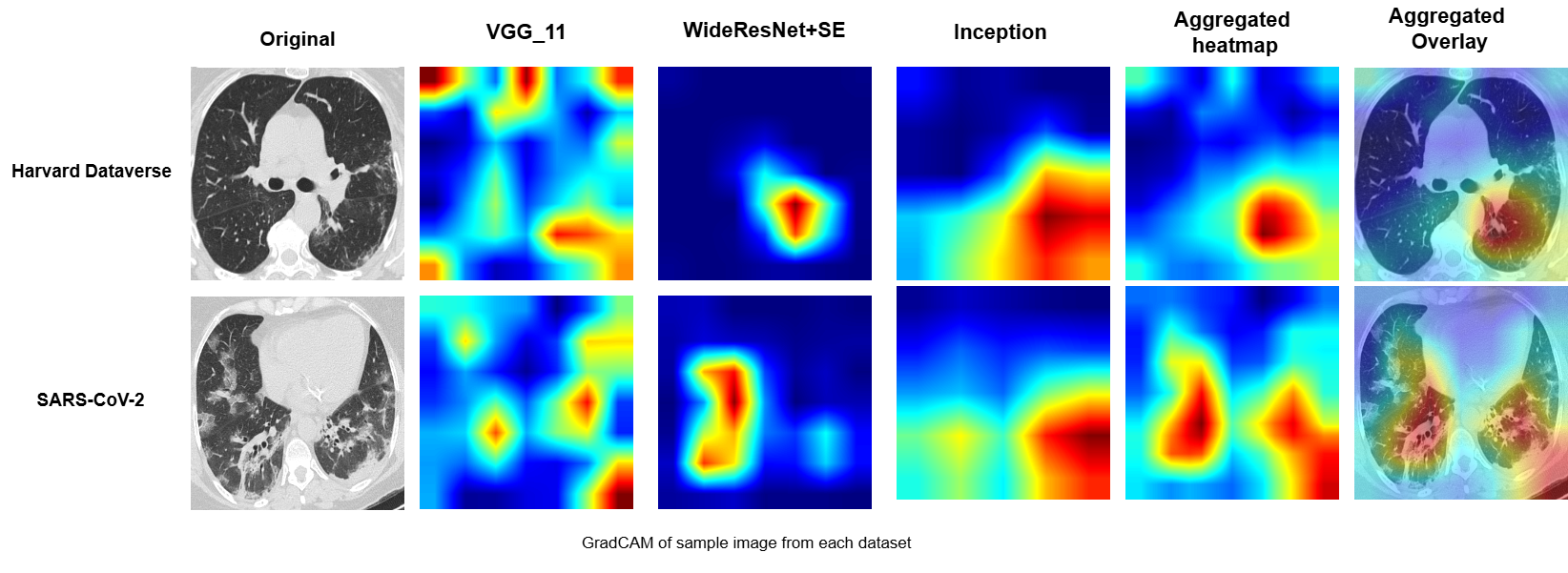}
    \caption{GradCAM of sample image from each dataset }
    \label{fig:GradCAM }
\end{figure}

The Grad-CAM ~\cite{selvaraju2017} outputs from the three backbone models (VGG11, WideResNet50+SE, and InceptionV3) are shown in Figure~\ref{fig:GradCAM }, which include representative CT images from both the Harvard Dataverse and SARS-CoV-2 datasets. Each of the first three columns represents the respective attention maps of each of the three backbones.

The visualizations indicate different attentional behaviors in each of the backbone networks. VGG11 pays attention to multiple localized areas and fine-grained texture features inside the lungs. On the other hand, WideResNet50+SE creates relatively focused activation areas as a result of the feature recalibration through the Squeeze-and-Excitation block. InceptionV3 identifies larger contextual areas since of its ability for multi-scale feature extraction.

The fourth column shows the resulting heat map from merging the Grad-CAM heat maps of the three backbone networks. The fifth column shows the overlaid heat map on the original CT scan image, thus making it possible to interpret which anatomical areas contributed to the final prediction.

In the Harvard Dataverse case, the attention is paid to localized regions of the lungs, which make the largest contribution to the COVID-19 diagnosis. In the SARS-CoV-2 case, the model shows larger distributed regions of the lungs related to the imaging patterns of the disease. This suggests that the proposed CCAFN architecture gives priority to the lung regions rather than other image parts.

As can be seen, the application of the Grad-CAM method proves that the proposed CCAFN model not only gives accurate predictions but also provides valuable visual interpretations of the model predictions.

\subsection{Comparative Discussion}

Tables~\ref{tab:performance_metrics_Harvard_Dataverse} ,  ~\ref{tab:backbone_comparison_SARSCoV2} and \ref{tab:ccafn_classwise_comparison} provide a performance comparison between the proposed Confidence-Aware Calibration Fusion Network (CCAFN) and the reference Gompertz model. On the Harvard Dataverse dataset, the reference Gompertz model shows higher overall accuracy (98.90\%) with an average of 0.9700 confidence compared to the proposed CCAFN (94.40\%) with an average of 0.9155 confidence. Likewise, the reference Gompertz model outperforms CCAFN in terms of precision, recall, specificity, and F1 score, demonstrating exceptional performance on this dataset.

However, the proposed CCAFN compensates for one major drawback of the Gompertz model through confidence-aware adaptive fusion. In contrast to the reference Gompertz model, which applies the same fusion formula for fusing predictions from the backbones, CCAFN firstly scales logits of the backbone predictions by temperature scaling~\cite{guo2017calibration} and afterwards calculates calibrated probability and confidence scores. Then, a lightweight multilayer perceptron (MLP) takes these calibrated probabilities and confidence scores to learn sample-specific fusion weight per backbone. Thus, the framework has the opportunity to give more weight to the backbone prediction for a specific CT scan based on its reliability and reduce uncertainty of the prediction of others.
On the SARS-CoV-2 CT Scan dataset, the introduced CCAFN outperforms the Gompertz model, which obtains an accuracy of 98.93\% against the accuracy of 99.19\% obtained by the proposed method. In addition, CCAFN achieves 100\% precision score, along with other enhancements in the recall and F1-score, showcasing outstanding generalization ability on both classes. This result implies that the proposed fusion approach leveraging confidence awareness successfully utilizes the complimentary nature of VGG11, WideResNet50+SE, and InceptionV3, while being less affected by the unreliability of their predictions.

In summary, even though the Gompertz model outperforms the introduced approach on the Harvard Dataverse dataset, the proposed CCAFN is a more flexible and interpretable solution through probability calibration and adaptive confidence-aware fusion. Good performance of CCAFN on the SARS-CoV-2 CT Scan dataset demonstrates that the introduced technique provides good generalization ability as well. On top of that, the Gompertz formula is not able to adapt to the changing conditions; however, the introduced learning-based fusion approach is capable of adjusting the weight of each backbone based on the confidence of its predictions for each individual CT scan.

\section{Limitations}

\begin{itemize}
\item The suggested CCAFN framework is a binary classification system for COVID-19 and not a multi-class classifier for other forms of pulmonary diseases.

\item The addition of SE blocks increases channel-level attention, but does not help with transformer-level dependency modeling.

\item The model was tested using only two public CT imaging datasets; thus, further testing needs to be done using more extensive multi-centered datasets.

\item Practical considerations like compression, inference optimization, privacy preservation, and regulations were not taken into account during this study.

\end{itemize}

\section{Conclusion}
In this work, CCAFN (Confidence-Calibrated Adaptive Fusion Network) was proposed for COVID-19 classification from CT scan images using an ensemble learning approach. The framework combines VGG11, WideResNet50-2 with an SE block, and InceptionV3 to exploit complementary feature representations from different CNN architectures.

Unlike the fixed Gompertz-based fusion approach, CCAFN applies Temperature Scaling to calibrate the prediction probabilities of each backbone. A confidence-aware Fusion MLP then learns sample-specific weights to adaptively combine the calibrated predictions, allowing the contribution of each backbone to vary according to its confidence.

Experimental evaluation on the Harvard Dataverse and SARS-CoV-2 CT Scan datasets demonstrated promising classification performance compared with individual backbone models. The results indicate that the adaptive fusion strategy can effectively utilize complementary predictions from VGG11, WideResNet50-2 with SE, and InceptionV3.

Finally, Grad-CAM provides visual explanations by highlighting regions that contribute to the predictions of individual backbones and the ensemble. Future work will focus on extending CCAFN to multi-class diagnosis, evaluating it on larger multi-center datasets, and exploring optimization strategies for practical clinical deployment.

On the whole, the CCAFN framework is more flexible, calibrated, and interpretable than traditional ensemble models in CT scan classification of COVID-19 cases without compromising efficiency via architectural changes such as the SE block and temperature scaling module.

The future works will be devoted to adaptation of the new framework to multi-class diagnosis problems, testing its generalization abilities on larger multi-center datasets with diverse population and imaging settings, as well as to investigation of the deployment-oriented optimizations of the new approach.

\balance


\begin{thebibliography}{00}

\bibitem{kundu2021}
R. Kundu, R. Das, Z. W. Geem, G. Han, and R. Sarkar, ``Fuzzy rank-based fusion of CNN models using Gompertz function for screening COVID-19 CT-scans,'' \textit{Scientific Reports}, vol. 11, p. 14133, 2021.


\bibitem{tian2022}
Y. Tian \textit{et al.}, ``VitCNX: Hybrid ensemble of Vision Transformer and ConvNeXt for COVID-19 CT classification,'' \textit{PubMed Central}, 2022. 

\bibitem{aversano2023}
L. Aversano \textit{et al.}, ``COVID-19 diagnosis from CT images with CNN and Contourlet Transform,'' \textit{Scientific Reports}, vol. 13, 2023. 


\bibitem{semwal2024}
A. Semwal \textit{et al.}, ``Integrated ensemble CNN with explainable AI for COVID-19 detection from CT scans,'' \textit{Scientific Reports}, vol. 14, 2024. 

\bibitem{alharbi2026}
F. Alharbi \textit{et al.}, ``Dual-path lightweight CNN framework with explainable AI for COVID-19 CT classification,'' \textit{Scientific Reports}, vol. 16, 2026.

\bibitem{thapar2026}
Thapar \textit{et al.}, ``A Heterogeneous Ensemble for Multi-Center COVID-19 Classification from Chest CT Scans   '' \textit{arXiv preprint}, 2026.

\bibitem{eduardo2020}
P. Eduardo, ``SARS-CoV-2 CT-Scan Dataset,'' \textit{Kaggle}, 2020. [Online]. Available: \url{https://www.kaggle.com/datasets/plameneduardo/sarscov2-ctscan-dataset}


\bibitem{soares2020}
E. Soares \textit{et al.}, ``SARS-CoV-2 CT-Scan Dataset,'' \textit{Harvard Dataverse}, 2020. [Online]. Available: \url{https://dataverse.harvard.edu/dataset.xhtml?persistentId=doi:10.7910/DVN/SZDUQX}
\bibitem{guo2017calibration}
C. Guo, G. Pleiss, Y. Sun, and K. Q. Weinberger, ``On calibration of modern neural networks,'' in \textit{Proc. 34th Int. Conf. Machine Learning (ICML)}, 2017, pp. 1321--1330. 

\bibitem{hu2018senet}
J. Hu, L. Shen, and G. Sun, ``Squeeze-and-excitation networks,'' in \textit{Proc. IEEE Conf. Computer Vision and Pattern Recognition (CVPR)}, 2018, pp. 7132--7141.

\bibitem{zagoruyko2016wideresnet}
S. Zagoruyko and N. Komodakis, ``Wide residual networks,'' \textit{arXiv preprint arXiv:1605.07146}, 2016. 

\bibitem{simonyan2015vgg}
K. Simonyan and A. Zisserman, ``Very deep convolutional networks for large-scale image recognition,'' in \textit{Int. Conf. Learning Representations (ICLR)}, 2015.
\bibitem{szegedy2016inception}
C. Szegedy, V. Vanhoucke, S. Ioffe, J. Shlens, and Z. Wojna, ``Rethinking the inception architecture for computer vision,'' in \textit{Proc. IEEE Conf. Computer Vision and Pattern Recognition (CVPR)}, 2016, pp. 2818--2826.

\bibitem{selvaraju2017}
R. R. Selvaraju, M. Cogswell, A. Das, R. Vedantam, D. Parikh, and D. Batra, ``Grad-CAM: Visual explanations from deep networks via gradient-based localization,'' in \textit{Proc. IEEE Int. Conf. Computer Vision (ICCV)}, 2017, pp. 618--626.

\bibitem{ShaguftaHenna2021}

Henna, Shagufta and Azeez, Stephen and Bilal, Muhammad and Reiji, Aparna, ``A data-augmented approach to transfer learning for Covid-19 detection``,\textit{ AIP Conference Proceedings} , 2024.

\bibitem{baihaqi2024}
Baihaqi, G Restu and Shalsadilla, S Reditha and Maulidiya, A Maya Nur and Muflikhah, Lailil, ``Enhancing DenseNet accuracy in retinal disease classification with contrast limited adaptive histogram equalization`` \textit{Jurnal Ilmiah Teknik Elektro Komputer dan Informatika (JITEKI)}, 2024.

\bibitem{tjoa2022}
Tjoa, Elbert Alfredo and Yowan Nugraha Suparta, I Putu and Magdalena, Rita and Kumalasari CP, Nor, ``The use of CLAHE for improving an accuracy of CNN architecture for detecting pneumonia ``, In \textit{Proceeding SHS web of conferences}, 2022.

\bibitem{shorten2019}
Shorten, Connor and Khoshgoftaar, Taghi M, ``A survey on image data augmentation for deep learning``, Springer,2019.

\bibitem{gavas2021deep}
Gavas, Ekta and Olpadkar, Kaustubh,``Deep CNNs for peripheral blood cell classification``,in \textit{proceeding of CVPR}, 2021.
\end{thebibliography}
\end{document}